\documentclass[11pt]{article}
\usepackage{PRIMEarxiv}

\usepackage{mathptmx}
\usepackage{amsmath}
\usepackage{graphicx}
\usepackage{booktabs}
\usepackage{subcaption}
\usepackage[font=small,labelfont=bf]{caption}
\usepackage[numbers,sort&compress]{natbib}
\usepackage{xcolor}
\usepackage{enumitem}
\usepackage{float}
\usepackage[colorlinks=true,linkcolor=blue!50!black,citecolor=blue!50!black,urlcolor=blue!50!black]{hyperref}
\setlist{itemsep=2pt,topsep=3pt}
\newcommand{\Cp}{C_p}
\newcommand{\Fn}{\mathrm{Fn}}
\newcommand{\YD}{yacht $\rightarrow$ dredger}
\newcommand{\DY}{dredger $\rightarrow$ yacht}

\title{\Large\bfseries Transfer Learning of a Neural Ship Hydrodynamics Surrogate across Vessel Families}
\author{
 Kirsten Odendaal \\
  Maritime Research Institute Netherlands\\
  Wageningen, Netherlands \\
  \texttt{k.odendaal@marin.nl} \\
   \And
 George Drakoulas \\
  Damen Research\\
   Gorinchem, Netherlands\\
  \texttt{george.drakoulas@damen.com} \\
}
\date{}

\begin{document}
\maketitle

\begin{abstract}
\noindent Neural surrogates predict the hydrodynamics of a ship hull in a fraction of a second. Extending a surrogate to a new vessel type still requires a new set of costly simulations. Transfer learning can reduce this cost, but for ships it is unclear whether hull pressure and the free-surface wave field transfer equally well. This study extends the ShipNet surrogate to predict the wetted region, the hull pressure coefficient and the wave elevation from the dry hull geometry, the Froude number and the draft. We transfer the model in both directions between yachts and dredgers, using 840 nonlinear potential-flow simulations of 280 hulls. Full fine-tuning, head adaptation on a frozen encoder and low-rank adaptation (LoRA) are compared with training from scratch, at 5 to 100\% of the target training hulls and with three seeds. The best strategy depends on the predicted quantity. For hull pressure, LoRA gives the lowest mean error in 8 of 10 settings of transfer direction and data fraction. It matches a model trained from scratch on all target hulls with 5\% of the dredger training hulls and 50\% of the yacht training hulls. For the wave field, head adaptation gives the highest mean $R^2$ in 8 of 10 settings. With 5\% of the yacht training hulls, it reaches a wave $R^2$ of 0.93, against 0.44 from scratch. LoRA is less accurate on dredger waves. Adapters on every decoder stage close 48 to 78\% of this gap to head adaptation, while a higher adapter rank adds little. The target training data needed to extend a ship surrogate to a new vessel family thus depends on the adaptation strategy and on the predicted quantity.
\end{abstract}


% =====================================================================
\section{Introduction}\label{sec:intro}

Early ship design compares many hull variants. Each variant needs hydrodynamic data, such as the pressure on the hull and the waves generated by the hull. A potential-flow solver gives these fields in a few minutes per case, and a viscous solver needs far longer \cite{larsson2010ship}. Neural surrogates trained on such simulations predict the same fields in a fraction of a second. ShipNet is a graph neural network on the hull point cloud. It predicts the hull pressure and the free-surface elevation more than 550 times faster than the potential-flow solver it was trained on \cite{odendaal2026shipnet}.

A surrogate is accurate for designs that resemble its training data. ShipNet was trained on two families of yacht hulls. A new vessel type, such as a dredger, has a different shape and sails at a different speed range. Training a new surrogate for each type repeats the full cost of the simulations.

Transfer learning reuses a model trained on one task for a related task \cite{yosinski2014transferable}. In car aerodynamics, pretrained surrogates adapt to new vehicle families with few new samples. Pretraining across several CFD datasets reached the error of training from scratch with eight times fewer samples \cite{zhou2026crossdomain}. Low-rank adaptation (LoRA) \cite{hu2022lora} adapted a transformer surrogate to held-out vehicle families with 20 samples per family, where a frozen encoder failed \cite{keum2026adapting}. A benchmark of five surrogates found that full fine-tuning beat training from scratch in 17 of 40 comparisons and raised the error on the original domain \cite{nerrise2026measuring}.

Ship flow adds a free surface. A ship surrogate therefore predicts two fields of a different nature. The hull pressure is a value at each point of the hull surface. The wave elevation is a two-dimensional pattern around the hull, and its wavelength scales with the square of the Froude number. It is unclear whether both outputs transfer equally well between vessel families, and which adaptation strategy suits each of them.

This study addresses that question for yachts and dredgers. We extend ShipNet to take the full dry hull as input, so that the model also predicts the wetted region. We then transfer the model in both directions between the two families. Four main strategies are compared at five fractions of the target training hulls, with three training seeds each. All models are scored on the same held-out cases of both families. The contributions are as follows.
\begin{itemize}[topsep=0pt, itemsep=0.0pt, leftmargin=*]
  \item A full-geometry version of ShipNet. It predicts the wetted region, the hull pressure coefficient and the wave elevation from the dry hull, the Froude number and the draft.
  \item A controlled two-way transfer study between yachts and dredgers. The main campaign comprises 121 training runs on 840 potential-flow cases. A further 45 runs study adapter placement and rank.
  \item Evidence that the best adaptation strategy depends on the output. LoRA gives the lowest pressure error with little data. Head adaptation gives the most accurate wave fields.
  \item An ablation showing that adapter placement in the wave decoder matters more than adapter rank.
\end{itemize}

% =====================================================================
\section{Related work}\label{sec:related}

\paragraph{Neural surrogates for ship hydrodynamics}
Machine learning in ship hydrodynamics has mostly targeted integral quantities such as resistance. Field-level surrogates are more recent. Mazari et al.\ trained a deep learning model on RANS volume data of a container ship and coupled it to a CAD engine for hull optimisation \cite{mazari2023dlpo}. Ship-D provides 30,000 hull designs with drag measures for data-driven design \cite{bagazinski2023shipd}. APPSolver predicts ship flow fields point by point on unstructured meshes \cite{huo2026appsolver}. APPv2 extends this to viscous free-surface fields and hull pressure for 11 parent hulls of several ship types and 158 hulls morphed between them, and tests generalisation on held-out hulls \cite{han2026appv2}. ShipNet predicts hull pressure and the free-surface elevation from a hull point cloud and the ship speed \cite{odendaal2026shipnet}.

Transfer learning in ship hydrodynamics has so far addressed scalar or low-dimensional outputs within one ship type. Lee and Lee transferred a neural network for viscous resistance and wake prediction between containerships of different sizes \cite{lee2023wake}. As far as we know, field-level transfer between vessel families with a free surface has not been studied.

\paragraph{Pretraining and transfer for flow surrogates}
Foundation models for partial differential equations pretrain on many systems and adapt to new ones \cite{mccabe2024mpp,hao2024dpot,herde2024poseidon}. These models mostly treat time-dependent problems on regular grids. Pretrained PDE transformers also outperform models trained from scratch on downstream tasks \cite{holzschuh2025pdetransformer}. Steady flows around complex geometry are closer to ship design. For such flows, pretraining across several CFD datasets lowered the data needed for a new domain \cite{zhou2026crossdomain}. The gain from pretraining depends on the target data budget and on how far the target lies from the source, as shown for airfoil families \cite{bhargav2026distribution}. Geometry-only pretraining reduced the simulations needed for car aerodynamics \cite{chlon2026geometry}. UniField trains one model on surface pressure around vehicles, trains and aircraft \cite{zou2025unifield}.

The closest studies to ours adapt car surrogates to new vehicle families \cite{keum2026adapting,nerrise2026measuring}. They found that LoRA adapts well with few samples and that a frozen encoder can fail on new shapes. They also found that normalisation statistics need care. These studies predict one kind of surface field. Our study adds a second output, the wave field, and compares how the two outputs respond to the same adaptation.

\paragraph{Parameter-efficient adaptation}
Head adaptation keeps a pretrained encoder fixed and retrains the output layers. It is the classical feature-extraction form of transfer \cite{yosinski2014transferable}. LoRA freezes the pretrained parameters and learns a low-rank update for selected layers \cite{hu2022lora}. It has been used to adapt PDE foundation models \cite{rautela2025morph} and has been compared with fine-tuning for neural-operator transfer \cite{fan2025cno}. Its benefit depends on the architecture. On Fourier neural operators, adapters that place capacity on the dominant frequencies of the solution outperformed LoRA \cite{zhang2025fadapter}.

% =====================================================================
\section{Method}\label{sec:method}

\subsection{Full-geometry ShipNet}\label{sec:model}
\begin{figure}[t]
  \centering
  \begin{subfigure}{\linewidth}
    \centering
    \includegraphics[width=\linewidth]{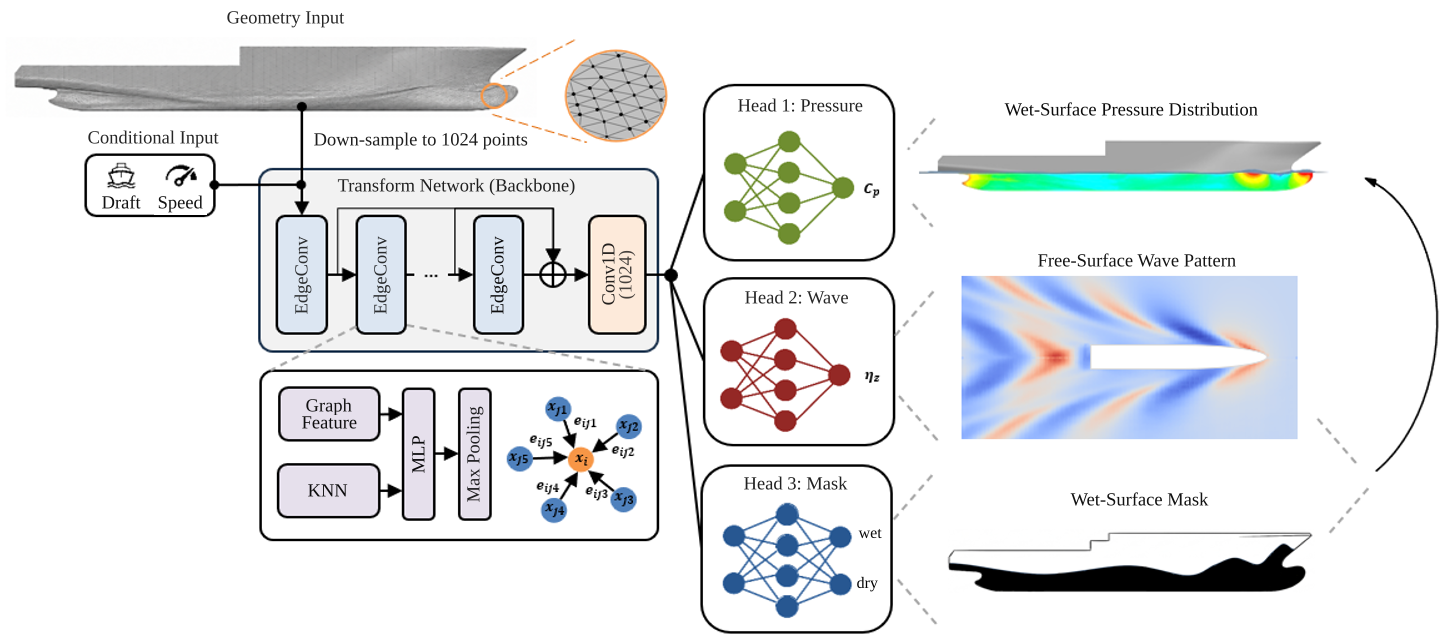}
    \caption{Full-geometry ShipNet}
  \end{subfigure}
  \par\medskip
  \begin{subfigure}{\linewidth}
    \centering
    \includegraphics[width=\linewidth]{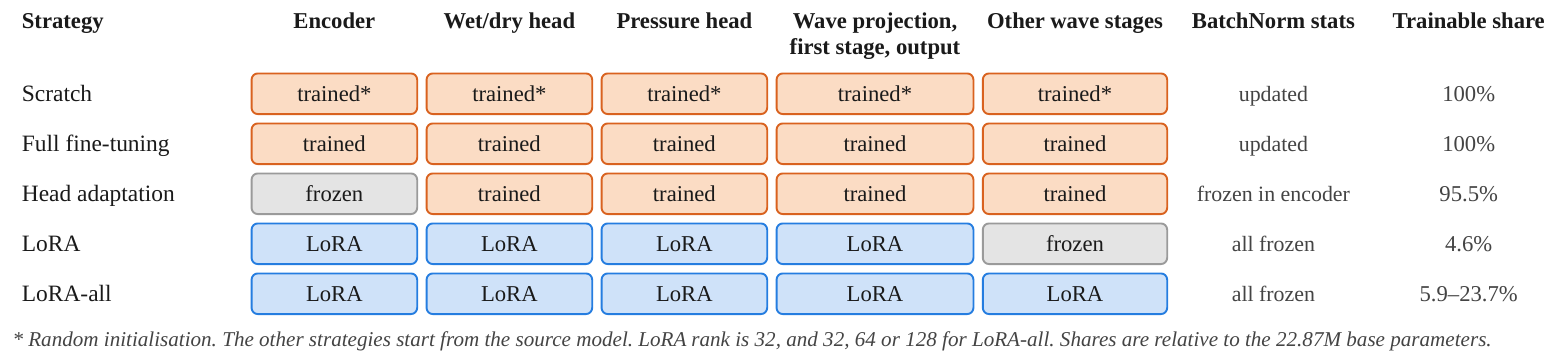}
    \caption{Parts of the model that each strategy trains}
  \end{subfigure}
  \par\medskip
  \begin{subfigure}{\linewidth}
    \centering
    \includegraphics[width=\linewidth]{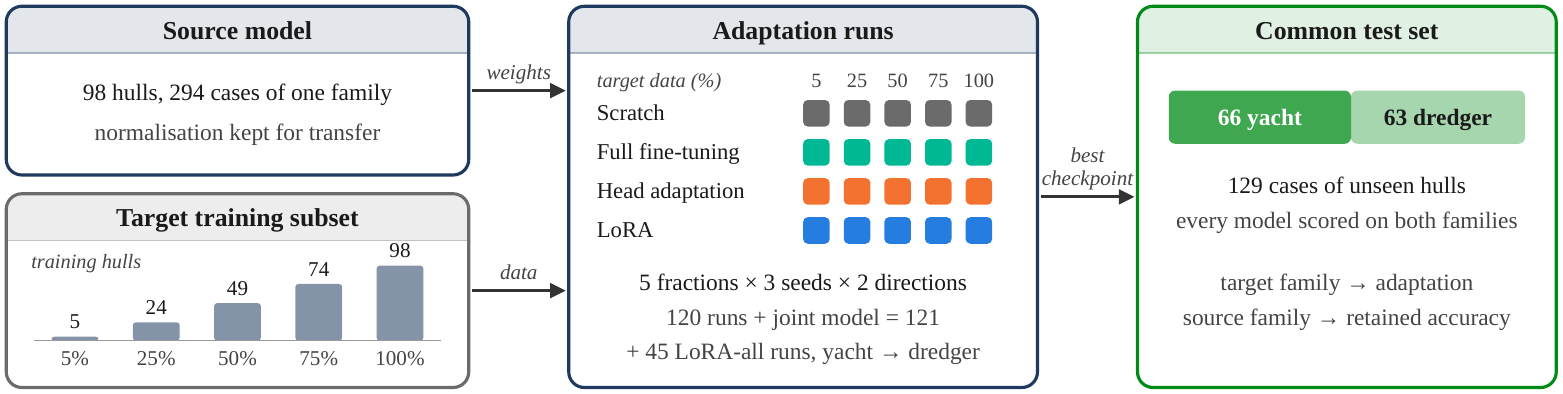}
    \caption{Transfer protocol}
  \end{subfigure}
  \caption{Method overview. (a) The full-geometry ShipNet. (b) The parts of the model that each adaptation strategy trains, freezes or adapts with LoRA. (c) The transfer protocol, run once in each direction.}
  \label{fig:method}
\end{figure}

The original ShipNet takes the wetted hull surface as input \cite{odendaal2026shipnet}. That surface depends on the sinkage, trim and wave profile along the hull, which are known only after a simulation. We therefore extend the model to take the full dry hull and to predict the wetted region itself (Figure~\ref{fig:method}a).

The input is a cloud of 1024 points, sampled from the hull surface with farthest-point sampling. The same points serve all speeds of a hull. Coordinates are scaled by the hull length $L$, and each point carries $(x, y, z, \Fn)$, with $\Fn = U/\sqrt{gL}$. The vertical coordinate is zero at the nominal waterline. The draft input is the depth of the lowest hull point below this plane, so every head sees it through the geometry. An input transform network \cite{qi2017pointnet} and a DGCNN encoder \cite{wang2019dgcnn} with three EdgeConv blocks and $k = 40$ neighbours produce point features and a global latent vector of size 1024. The encoder contains about 1.0 million of the 22.87 million model parameters.

The model has three parallel prediction heads. The wet/dry head classifies each point as wet or dry. The pressure head predicts $\Cp$ at each point from the point features and the global latent vector. The wave head maps the global latent vector to the free-surface elevation $\eta/L$ on a $256 \times 256$ grid. It receives $\Fn$ and the nominal draft $T/L$ as explicit inputs. A linear projection first forms a $4 \times 4$ feature map. Six up-sampling stages in a U-Net-like decoder \cite{ronneberger2015unet} then raise it to the full grid. The projection holds 16.8 million parameters and the up-sampling stages about 3.8 million, so the wave head carries most of the model. After inference, the predicted wet mask is applied to the pressure output.

The training loss is
\begin{equation}
  \mathcal{L} = \mathcal{L}_{\mathrm{wet}} + \mathcal{L}_{C_p} + 0.5\,\mathcal{L}_{\mathrm{wave}}.
  \label{eq:loss}
\end{equation}
$\mathcal{L}_{\mathrm{wet}}$ is the binary cross-entropy on a soft wet target, defined in Section~\ref{sec:data}. $\mathcal{L}_{C_p}$ is the mean squared error of the normalised $\Cp$ on the points that are wet in the reference solution. $\mathcal{L}_{\mathrm{wave}}$ combines an $L_1$ term, a multiscale structural similarity term \cite{wang2003msssim} and an $L_1$ term on Sobel gradients, with weights 0.3, 0.5 and 0.2. It is evaluated on the grid cells outside the hull footprint.

\subsection{Adaptation strategies}\label{sec:strategies}
A source model is trained on one family and then adapted to the other family. We compare four strategies (Figure~\ref{fig:method}b and Table~\ref{tab:strategies}).

\begin{enumerate}[topsep=0pt, itemsep=0.0pt, leftmargin=*]
    \item \textbf{Scratch} trains all parameters from a random start on the target data only. It is the baseline without transfer.
    \item \textbf{Full fine-tuning (FT)} starts from the source model and updates all parameters.
    \item \textbf{Head adaptation (HA)} freezes the encoder, including its BatchNorm statistics \cite{ioffe2015batchnorm}. It retrains the three heads, starting from the source model. Because the heads hold most of the parameters, HA trains 95.5\% of the model.
    \item \textbf{LoRA} freezes all original parameters and BatchNorm statistics. It adds a trainable low-rank update to selected linear and convolution layers \cite{hu2022lora},
\begin{equation}
  y = W_0 x + \frac{\alpha}{r} B A x,
  \label{eq:lora}
\end{equation}
where $W_0$ is the frozen weight matrix, $A$ and $B$ are trainable matrices of rank $r$, and $\alpha$ scales the update. The main variant uses $r = 32$ and $\alpha = 64$. It places adapters in the input transform, the encoder, the wet/dry and pressure heads, and three parts of the wave decoder. These are the projection, the first up-sampling stage and the output layer (Appendix~\ref{app:adapters}). The other five up-sampling stages stay frozen. We call this the bottleneck variant, or simply LoRA. It adds 1.05 million trainable parameters, 4.6\% of the base model size. In preliminary runs where LoRA updated the BatchNorm statistics, it collapsed at 5\% target data. All LoRA runs therefore keep these statistics frozen.
\end{enumerate}

\paragraph{Adapter ablation}
A further variant, LoRA-all, adds adapters to every up-sampling stage of the wave decoder. It serves as an ablation of adapter placement and rank, outside the main comparison. It is evaluated for \YD\ only, at ranks 32, 64 and 128 with $\alpha = 2r$, and adds 5.9 to 23.7\% of the base model size.

\begin{table}[t]
\centering
\footnotesize
\setlength{\tabcolsep}{4pt}
\caption{Adaptation strategies. All strategies except scratch start from the source model. Share is the number of trainable parameters relative to the 22.87 million parameters of the base model. LoRA adapters are added to the base model. LoRA-all is an ablation for \YD\ only.}
\label{tab:strategies}
\begin{tabular}{llllrr}
\toprule
Strategy & Trained parts & BatchNorm statistics & Output normalisation & Trainable parameters & Share \\
\midrule
Scratch & all, from a random start & updated & own & 22.87M & 100\% \\
FT & all & updated & source & 22.87M & 100\% \\
HA & three heads & frozen in encoder & source & 21.84M & 95.5\% \\
LoRA & adapters, bottleneck & frozen & source & 1.05M & 4.6\% \\
\midrule
LoRA-all, $r=32$ & adapters, all wave stages & frozen & source & 1.36M & 5.9\% \\
LoRA-all, $r=64$ & adapters, all wave stages & frozen & source & 2.71M & 11.9\% \\
LoRA-all, $r=128$ & adapters, all wave stages & frozen & source & 5.42M & 23.7\% \\
\bottomrule
\end{tabular}
\end{table}

% =====================================================================
\section{Experimental setup}\label{sec:setup}

\subsection{Data}\label{sec:data}
The data come from RAPID, a nonlinear potential-flow panel method \cite{raven1996rapid}. RAPID solves for the free surface together with the dynamic sinkage and trim of the hull. Each case gives the pressure on the wetted hull and the free-surface elevation.

The yacht data are those of ShipNet \cite{odendaal2026shipnet}. Two parent hulls, one with a straight bow (YST) and one with a bulbous bow (YBB), were each varied into 70 designs with Latin hypercube sampling. The variations act on the bow region and the fore shoulder (Table~\ref{tab:params}). All yachts keep the parent length of 99.36\,m between perpendiculars and a draft of 4.25\,m. The yacht data use $L = 100$\,m as reference length.

\begin{figure}[t]
  \centering
  \begin{subfigure}[b]{0.43\linewidth}
    \centering
    \includegraphics[width=\linewidth]{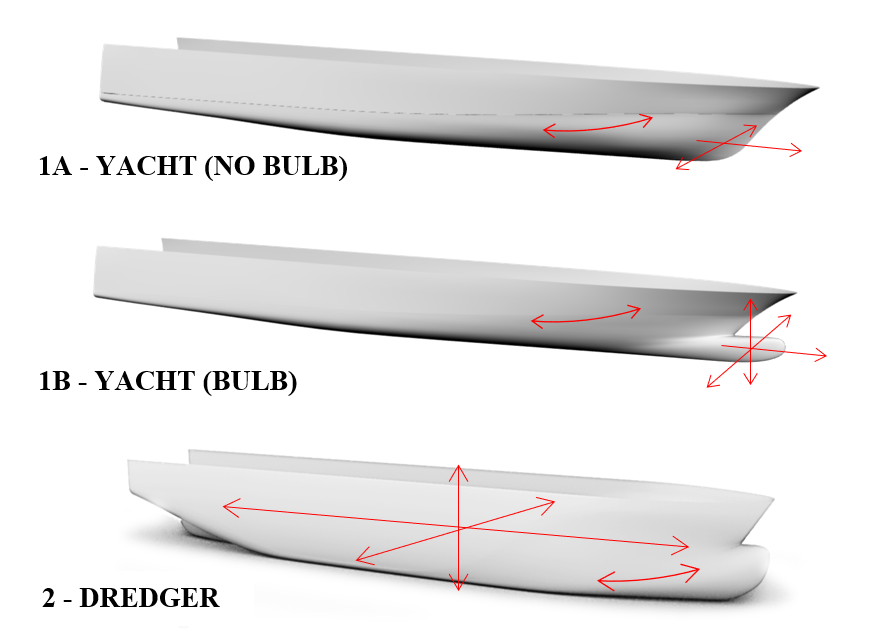}
    \caption{Parent hulls and varied features}
  \end{subfigure}\hfill
  \begin{subfigure}[b]{0.55\linewidth}
    \centering
    \includegraphics[width=\linewidth]{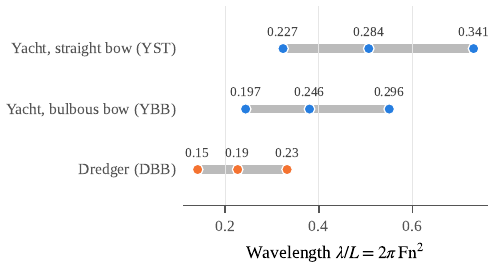}
    \caption{Operating points, labelled with $\Fn$}
  \end{subfigure}
  \caption{The two vessel families. (a) The straight-bow yacht, the bulbous-bow yacht and the dredger, with arrows marking the varied features. (b) Wavelength relative to hull length at each operating point.}
  \label{fig:data}
\end{figure}

The dredger data (DBB) are new. One parent dredger was varied into 140 designs with Latin hypercube sampling. Four global parameters change within $\pm15\%$ of the parent (Table~\ref{tab:params}). Moving the fore shoulder aft reduces the entrance angle. The dredger lengths range from 86.7 to 106.5\,m and the drafts from 6.51 to 8.89\,m. Because these changes alter the draft, the nominal draft enters the model as an input. Figure~\ref{fig:data}a shows the three parent hulls and the varied features.
%% NOTE HERE: please add the RAPID settings for the dredgers (hull panels, free-surface panels, domain size), or confirm they match the yacht setup in ShipNet.

Each hull is run at three operating points (Table~\ref{tab:data}). The dredgers use three fixed Froude numbers, so their speeds scale with hull length. The yachts use three fixed speeds per bow form, and because all yachts share one length, each bow form also has three fixed Froude numbers. In total the data hold 840 cases.

Before training, the wetted hull is returned from its dynamic pose to its nominal pose. The reference $\Cp$ and the wet/dry labels are then mapped from the simulated surface onto the 1024 points. Each point gets a soft wet label $\exp[-(d/\sigma)^2]$, where $d$ is its distance to the simulated wetted surface and $\sigma = 0.003L$. A point counts as wet in the reference when $d \le 10^{-4}L$. $\Cp$ is the total gauge pressure divided by $\tfrac{1}{2}\rho U^2$. The wave elevation is interpolated onto a fixed grid in hull lengths, with $x/L$ from $-0.7$ to $1.2$ and $z/L$ from 0 to 0.7.

\begin{table}[t]
\centering
\footnotesize
\setlength{\tabcolsep}{3.2pt}
\caption{Dataset. YST and YBB are the straight-bow and bulbous-bow yachts, and DBB the dredgers. $L$ is the reference length for $\Fn$ and for scaling the geometry, and $T$ is the nominal draft. $\lambda/L = 2\pi\Fn^2$ is the transverse wavelength relative to $L$. Train, validation and test counts are hulls.}
\label{tab:data}
\begin{tabular}{lrcccccr}
\toprule
Group & Hulls & $L$ [m] & $T$ [m] & Speeds [kn] & $\Fn$ & $\lambda/L$ & Train/val./test \\
\midrule
YST & 70 & 100 & 4.25 & 13.84, 17.30, 20.76 & 0.227, 0.284, 0.341 & 0.32--0.73 & 49/10/11 \\
YBB & 70 & 100 & 4.25 & 12, 15, 18 & 0.197, 0.246, 0.296 & 0.24--0.55 & 49/10/11 \\
DBB & 140 & 86.7--106.5 & 6.51--8.89 & 8.5--9.4, 10.8--11.9, 13.0--14.5 & 0.15, 0.19, 0.23 & 0.14--0.33 & 98/21/21 \\
\midrule
Total & 280 & & & & & & 196/41/43 \\
\bottomrule
\end{tabular}
\end{table}

\begin{table}[t]
\centering
\footnotesize
\caption{Design parameters varied by Latin hypercube sampling. Yacht ranges are the extremes given in ShipNet \cite{odendaal2026shipnet}.}
\label{tab:params}
\begin{tabular}{lll}
\toprule
Group & Parameter & Range \\
\midrule
YST & Stem extension & 99.3 to 109.6\,m \\
 & Entrance angle & $0^\circ$ to $-7.5^\circ$ \\
 & Fore shoulder & 0 to $+0.5$\,m \\
\addlinespace[2pt]
YBB & Bulb length & 103.0 to 107.8\,m \\
 & Bulb width & 1.20 to 1.62\,m \\
 & Bulb height & 3.50 to 4.30\,m \\
 & Entrance angle & $0^\circ$ to $-7.5^\circ$ \\
 & Fore shoulder & 0 to $+0.5$\,m \\
\addlinespace[2pt]
DBB & Length, beam and depth & $\pm15\%$ of the parent \\
 & Fore-shoulder position & $\pm15\%$ of the parent \\
\bottomrule
\end{tabular}
\end{table}

\subsection{Transfer protocol}\label{sec:protocol}
We study two directions, \YD\ and \DY. Hulls are split into training, validation and test sets, so all speeds of a hull fall in one set. Straight-bow and bulbous-bow yachts with the same design number also share a set. This gives 98 training hulls per family (Table~\ref{tab:data}).

Each strategy is trained on 5, 25, 50, 75 or 100\% of the target training hulls, which is 5, 24, 49, 74 or 98 hulls. The hulls for each fraction are drawn once with a fixed seed and are the same for every strategy. Each configuration is trained with three seeds (3, 24 and 65). Early stopping uses the full target validation split of 20 or 21 hulls at every fraction. The fractions therefore count the target training hulls only.

Three reference models are trained on all training hulls, one per family and one joint model on both families. The two single-family models are the source models for transfer, and they also serve as the seed-3 scratch runs at full data. The main campaign therefore comprises 121 runs. A further 45 runs cover LoRA-all (Figure~\ref{fig:method}c).

All runs use Adam \cite{kingma2015adam} with a learning rate of $10^{-4}$, a batch size of four and dropout of 0.4. Training stops after at most 150 epochs, or after 20 epochs without improvement of the total validation loss. The checkpoint with the lowest validation loss is tested. The $\Cp$ and wave targets are normalised with their mean and standard deviation over the training cases. Scratch and reference models compute these statistics from their own training data. Transfer runs keep the statistics of the source model, as recommended in \cite{keum2026adapting}. The main campaign ran on an RTX~4000 Ada laptop GPU and the LoRA-all runs on an RTX~5090.

Every model is tested on the same 129 held-out cases, 66 yacht and 63 dredger cases. The score on the target family measures the adaptation. The score on the source family measures how much accuracy on the original family remains.

\subsection{Metrics}\label{sec:metrics}
Pressure accuracy uses the raw output of the pressure head on the points that are wet in the reference solution. Errors of the wet/dry head therefore stay out of the pressure scores. We report the mean absolute error (MAE) of $\Cp$ and the coefficient of determination $R^2$, both computed per case and averaged over the cases. Hydrostatic pressure makes up most of the total $\Cp$, so methods are compared mainly by MAE.

Wave accuracy is measured on the grid cells outside the hull footprint. We report the wave $R^2$ per case, averaged over the cases, and the MAE in metres at full scale. Comparisons use the wave $R^2$, because it is computed per case and stays comparable across hulls of different size. Wet accuracy is the share of hull points whose predicted label, with a threshold of 0.5, matches the reference.

Each combination of transfer direction and data fraction forms one setting, which gives 10 settings per output. All results are means over three seeds with the population standard deviation. We express the data needs of each strategy with two criteria. For pressure, we take the smallest fraction at which the mean $\Cp$ MAE reaches that of scratch trained on all target hulls. For waves, we take the smallest fraction at which the mean wave $R^2$ reaches the reference minus 0.01.

% =====================================================================
\section{Results}\label{sec:results}

\subsection{Reference models and zero-shot transfer}\label{sec:reference}
Table~\ref{tab:reference} lists the three reference models on both test sets. The single-family models are accurate on their own family. The yacht model reaches a $\Cp$ MAE of 0.046 and a wave $R^2$ of 0.967. The dredger model reaches a $\Cp$ MAE of 0.162 and a wave $R^2$ of 0.928. Dredger $\Cp$ spans a wider range because of the lower Froude numbers, which raises its MAE.

Both models fail on the other family without target data. Applied to dredgers, the yacht model has a $\Cp$ MAE of 2.23 and a wave $R^2$ of $-2.94$. Applied to yachts, the dredger model has a $\Cp$ MAE of 1.17 and a wave $R^2$ of $-0.41$. Both directions therefore need target data.

The joint model keeps the wave accuracy of the specialists, with a wave $R^2$ of 0.975 on yachts and 0.936 on dredgers. Its yacht pressure error is four times that of the yacht specialist, with a $\Cp$ MAE of 0.182 against 0.046. A likely cause is the wider dredger $\Cp$ range, which dominates the shared pressure loss. This model was trained with one seed, and the cause remains untested.

\begin{table}[t]
\centering
\footnotesize
\caption{Reference models trained on all training hulls, one seed each. Rows on the other family are zero-shot.}
\label{tab:reference}
\begin{tabular}{llccccc}
\toprule
Model & Test family & $\Cp$ MAE & $\Cp$ $R^2$ & Wave $R^2$ & Wave MAE [m] & Wet accuracy \\
\midrule
Yacht & yacht & 0.046 & 0.982 & 0.967 & 0.019 & 0.967 \\
Yacht & dredger & 2.231 & $-0.94$ & $-2.94$ & 0.102 & 0.971 \\
Dredger & dredger & 0.162 & 0.985 & 0.928 & 0.017 & 0.991 \\
Dredger & yacht & 1.172 & $-6.41$ & $-0.41$ & 0.152 & 0.769 \\
Joint & yacht & 0.182 & 0.820 & 0.975 & 0.017 & 0.976 \\
Joint & dredger & 0.201 & 0.980 & 0.936 & 0.015 & 0.983 \\
\bottomrule
\end{tabular}
\end{table}

\subsection{Target-family adaptation}\label{sec:target}

\begin{figure}[t]
  \centering
  \includegraphics[width=\linewidth]{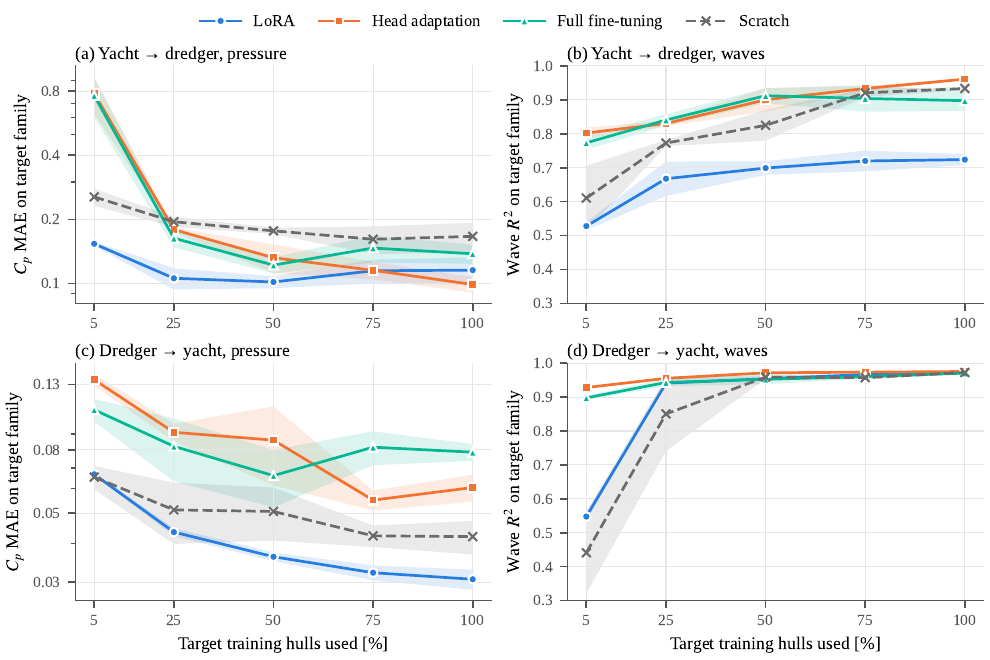}
  \caption{Accuracy on the target family against the share of target training hulls. Lines show the mean over three seeds and bands the standard deviation. (a,c) Hull pressure coefficient MAE on a log scale. (b,d) Wave $R^2$.}
  \label{fig:transfer}
\end{figure}

\paragraph{Hull pressure}
Table~\ref{tab:pressure} and Figure~\ref{fig:transfer}a,c compare the pressure error of the four strategies. LoRA has the lowest mean error in 8 of the 10 settings. At \YD\ with 75\% data, HA equals LoRA to three decimals.

For \YD, LoRA lowers the error by 29 to 46\% relative to scratch at every fraction. With 5\% of the dredger hulls, LoRA reaches a $\Cp$ MAE of 0.154 against 0.255 from scratch. This is already below the error of scratch trained on all dredger hulls, 0.166. FT reaches that level at 25\%, HA at 50\% and scratch itself at 75\% (Table~\ref{tab:datafrac}). FT and HA do poorly at 5\%, with about three times the error of scratch. HA gives the lowest error at full data, 0.099.

For \DY, scratch and LoRA give similar errors at 5\%, with a $\Cp$ MAE of 0.065 and 0.067. From 25\% onwards LoRA lowers the error by 15 to 28\% relative to scratch. It matches full-data scratch with 50\% of the yacht hulls, where scratch itself needs 75\%. FT and HA stay above the scratch error at every fraction in this direction. Per bow form, LoRA and scratch reach similar accuracy on straight-bow and bulbous-bow yachts (Appendix, Table~\ref{tab:bow}).

\begin{table}[t]
\centering
\footnotesize
\setlength{\tabcolsep}{4pt}
\caption{Hull pressure error on the target family, $C_p$ MAE as mean $\pm$ standard deviation over three seeds. Bold marks the lowest mean per data fraction and direction.}
\label{tab:pressure}
\resizebox{\linewidth}{!}{%
\begin{tabular}{lcccccccc}
\toprule
 & \multicolumn{4}{c}{Yacht $\rightarrow$ dredger} & \multicolumn{4}{c}{Dredger $\rightarrow$ yacht} \\
\cmidrule(lr){2-5}\cmidrule(lr){6-9}
Data & Scratch & FT & HA & LoRA & Scratch & FT & HA & LoRA \\
\midrule
5\% & 0.255 $\pm$ 0.023 & 0.763 $\pm$ 0.159 & 0.781 $\pm$ 0.155 & \textbf{0.154 $\pm$ 0.004} & \textbf{0.065 $\pm$ 0.006} & 0.108 $\pm$ 0.009 & 0.134 $\pm$ 0.006 & 0.067 $\pm$ 0.001 \\
25\% & 0.195 $\pm$ 0.010 & 0.163 $\pm$ 0.015 & 0.179 $\pm$ 0.004 & \textbf{0.106 $\pm$ 0.012} & 0.051 $\pm$ 0.011 & 0.082 $\pm$ 0.019 & 0.091 $\pm$ 0.006 & \textbf{0.044 $\pm$ 0.001} \\
50\% & 0.177 $\pm$ 0.006 & 0.122 $\pm$ 0.011 & 0.132 $\pm$ 0.020 & \textbf{0.102 $\pm$ 0.007} & 0.051 $\pm$ 0.010 & 0.066 $\pm$ 0.014 & 0.086 $\pm$ 0.024 & \textbf{0.036 $\pm$ 0.001} \\
75\% & 0.161 $\pm$ 0.024 & 0.147 $\pm$ 0.021 & \textbf{0.115 $\pm$ 0.011} & \textbf{0.115 $\pm$ 0.015} & 0.042 $\pm$ 0.003 & 0.082 $\pm$ 0.010 & 0.055 $\pm$ 0.004 & \textbf{0.032 $\pm$ 0.002} \\
100\% & 0.166 $\pm$ 0.026 & 0.138 $\pm$ 0.014 & \textbf{0.099 $\pm$ 0.008} & 0.115 $\pm$ 0.017 & 0.042 $\pm$ 0.005 & 0.079 $\pm$ 0.005 & 0.061 $\pm$ 0.006 & \textbf{0.031 $\pm$ 0.002} \\
\bottomrule
\end{tabular}}
\end{table}

\paragraph{Wave field}
The wave results follow a different pattern (Table~\ref{tab:wave} and Figure~\ref{fig:transfer}b,d). HA gives the highest mean wave $R^2$ in 8 of the 10 settings. FT is best in the other two, \YD\ at 25 and 50\%.

The gain from transfer is largest with little data. With 5\% of the yacht hulls, HA reaches a wave $R^2$ of 0.928 and FT 0.898, against 0.441 from scratch. HA also lowers the wave MAE from 0.077 to 0.026\,m. With 5\% of the dredger hulls, HA reaches 0.802 against 0.610 from scratch. HA reaches the wave reference with 75\% of the dredger hulls and 50\% of the yacht hulls. On dredgers FT and LoRA stay below this level at every tested fraction. On yachts LoRA reaches it at 75\% and FT at 100\%.

LoRA behaves differently in the two directions. On yachts it learns the waves well from 25\% of the data, with a wave $R^2$ of 0.941, and reaches 0.974 at full data. On dredgers it levels off at 0.724, below every other strategy at every fraction.

\paragraph{Wetted region}
Wet/dry accuracy lies between 0.97 and 0.99 for every strategy and fraction (Appendix~\ref{app:full}). The largest drop below scratch at any fraction is 0.008, so the choice of strategy hardly affects this output. Without target data, the yacht model already reaches 0.971 on dredgers, while the dredger model reaches 0.769 on yachts (Table~\ref{tab:reference}).

\begin{table}[t]
\centering
\footnotesize
\setlength{\tabcolsep}{4pt}
\caption{Wave prediction accuracy on the target family, wave $R^2$ as mean $\pm$ standard deviation over three seeds. Bold marks the highest mean per data fraction and direction.}
\label{tab:wave}
\resizebox{\linewidth}{!}{%
\begin{tabular}{lcccccccc}
\toprule
 & \multicolumn{4}{c}{Yacht $\rightarrow$ dredger} & \multicolumn{4}{c}{Dredger $\rightarrow$ yacht} \\
\cmidrule(lr){2-5}\cmidrule(lr){6-9}
Data & Scratch & FT & HA & LoRA & Scratch & FT & HA & LoRA \\
\midrule
5\% & 0.610 $\pm$ 0.096 & 0.773 $\pm$ 0.020 & \textbf{0.802 $\pm$ 0.016} & 0.528 $\pm$ 0.012 & 0.441 $\pm$ 0.120 & 0.898 $\pm$ 0.006 & \textbf{0.928 $\pm$ 0.001} & 0.548 $\pm$ 0.012 \\
25\% & 0.773 $\pm$ 0.009 & \textbf{0.841 $\pm$ 0.017} & 0.830 $\pm$ 0.008 & 0.668 $\pm$ 0.051 & 0.850 $\pm$ 0.109 & 0.943 $\pm$ 0.011 & \textbf{0.955 $\pm$ 0.004} & 0.941 $\pm$ 0.002 \\
50\% & 0.825 $\pm$ 0.045 & \textbf{0.912 $\pm$ 0.022} & 0.900 $\pm$ 0.034 & 0.699 $\pm$ 0.020 & 0.959 $\pm$ 0.005 & 0.952 $\pm$ 0.015 & \textbf{0.972 $\pm$ 0.001} & 0.954 $\pm$ 0.003 \\
75\% & 0.921 $\pm$ 0.012 & 0.904 $\pm$ 0.039 & \textbf{0.934 $\pm$ 0.008} & 0.720 $\pm$ 0.031 & 0.957 $\pm$ 0.006 & 0.960 $\pm$ 0.006 & \textbf{0.973 $\pm$ 0.001} & 0.966 $\pm$ 0.001 \\
100\% & 0.933 $\pm$ 0.004 & 0.898 $\pm$ 0.030 & \textbf{0.961 $\pm$ 0.001} & 0.724 $\pm$ 0.016 & 0.973 $\pm$ 0.004 & 0.971 $\pm$ 0.002 & \textbf{0.975 $\pm$ 0.001} & 0.974 $\pm$ 0.002 \\
\bottomrule
\end{tabular}}
\end{table}

\begin{table}[t]
\centering
\footnotesize
\caption{Smallest tested share of target training hulls at which a strategy reaches the full-data scratch reference. Pressure uses the mean $\Cp$ MAE. Waves use the mean wave $R^2$ with a margin of 0.01 below the reference. A dash means the reference was not reached.}
\label{tab:datafrac}
\begin{tabular}{lcccc}
\toprule
& \multicolumn{2}{c}{Yacht $\rightarrow$ dredger} & \multicolumn{2}{c}{Dredger $\rightarrow$ yacht} \\
\cmidrule(lr){2-3}\cmidrule(lr){4-5}
Strategy & Pressure & Waves & Pressure & Waves \\
\midrule
Scratch & 75\% & 100\% & 75\% & 100\% \\
FT & 25\% & -- & -- & 100\% \\
HA & 50\% & \textbf{75\%} & -- & \textbf{50\%} \\
LoRA & \textbf{5\%} & -- & \textbf{50\%} & 75\% \\
\bottomrule
\end{tabular}
\end{table}

\subsection{Adapter placement and rank}\label{sec:decoder}
\begin{figure}[t]
  \centering
  \includegraphics[width=\linewidth]{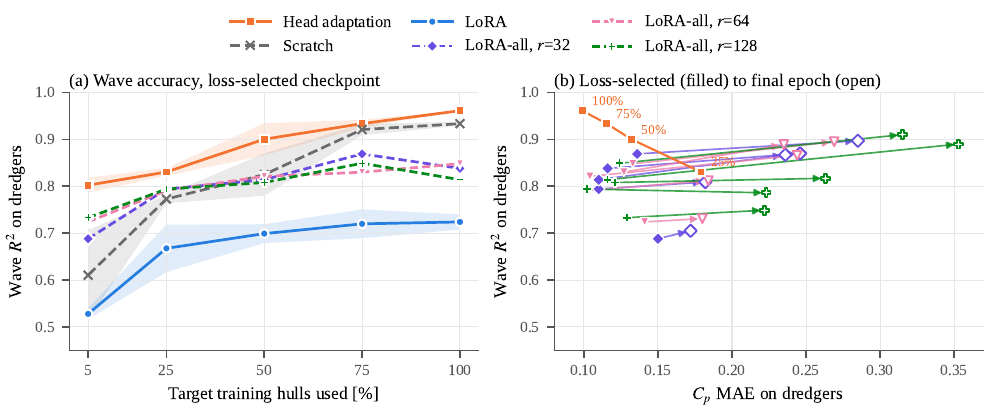}
  \caption{Adapter placement and rank in the wave decoder, \YD. (a) Wave $R^2$ against the share of target training hulls at the loss-selected checkpoint. Head adaptation, scratch and LoRA are shown with their seed bands. (b) Pressure error against wave $R^2$. Arrows run from the loss-selected checkpoint to the final epoch for each rank and fraction. Head adaptation is shown at 25 to 100\% for reference.}
  \label{fig:decoder}
\end{figure}

The low dredger wave accuracy of LoRA motivated a follow-up study of adapter placement and rank (Figure~\ref{fig:decoder} and Appendix~\ref{app:ablation}).

Placement has the largest effect. At rank 32, LoRA-all trains 0.31 million more parameters than LoRA and raises the wave $R^2$ by 0.11 to 0.16 at every fraction. This closes 48 to 78\% of the gap between LoRA and HA. LoRA-all also beats scratch at 5 and 25\%, with 0.688 and 0.794 against 0.610 and 0.773. From 50\% onwards scratch and HA stay ahead.

Rank has a smaller effect. Raising the rank from 32 to 128 adds 4.1 million parameters. At 5\%, ranks 64 and 128 reach 0.724 and 0.733, against 0.688 at rank 32. From 25\% onwards no rank is consistently best, and the seed bands of the three ranks overlap at several fractions. The pressure error stays at the LoRA level. LoRA-all reaches a $\Cp$ MAE of 0.102 to 0.150, close to the 0.102 to 0.154 of LoRA.

The checkpoint choice also matters (Figure~\ref{fig:decoder}b). Scoring the final epoch raises the wave $R^2$ for every rank at 50 to 100\% data, and it raises the pressure error. At rank 128 and 75\% data, the final epoch moves the wave $R^2$ from 0.849 to 0.910 and the $\Cp$ MAE from 0.124 to 0.315. The two outputs thus compete during adaptation. The checkpoint with the lowest total validation loss keeps the pressure accurate at the cost of some wave accuracy. Even the best final-epoch wave result stays below HA at the same fraction, 0.934. The final-epoch scores serve as a diagnostic, since the other strategies were scored at the loss-selected checkpoint only.

\subsection{Training cost}\label{sec:cost}
LoRA adds about one million trainable parameters per family to a shared source model, 4.6\% of the base model size. HA trains 95.5\% of the base model, and FT and scratch train all of it (Table~\ref{tab:strategies}). Training time depends more on the number of epochs than on the number of trainable parameters. All times below are means over the seeds of the main campaign, on one GPU. At full data, LoRA took 9 minutes against 16 for scratch in \YD, and 21 minutes against 18 in \DY. Many LoRA runs ran to the 150-epoch limit, in particular for \DY\ and at 5\% data. Appendix~\ref{app:full} gives the training time of every configuration.

\subsection{Predicted fields}\label{sec:fields}
\begin{figure}[p]
  \centering
  \begin{subfigure}{\linewidth}
    \centering
    \includegraphics[width=0.96\linewidth]{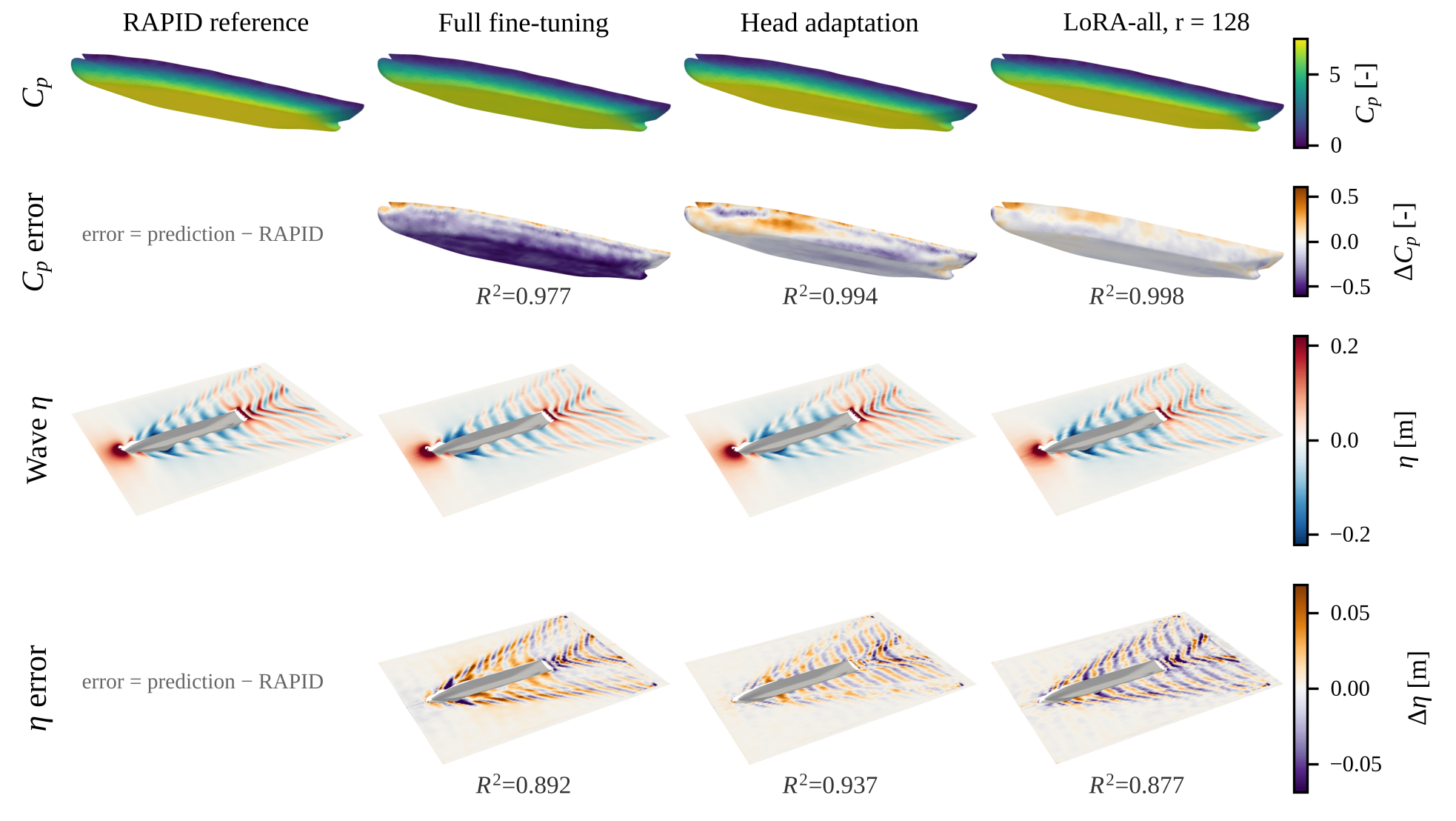}
    \caption{Yacht $\rightarrow$ dredger. Dredger test case with $L = 95.5$\,m at $\Fn = 0.15$. The last column is LoRA-all at rank 128.}
  \end{subfigure}
  \par\medskip
  \begin{subfigure}{\linewidth}
    \centering
    \includegraphics[width=0.96\linewidth]{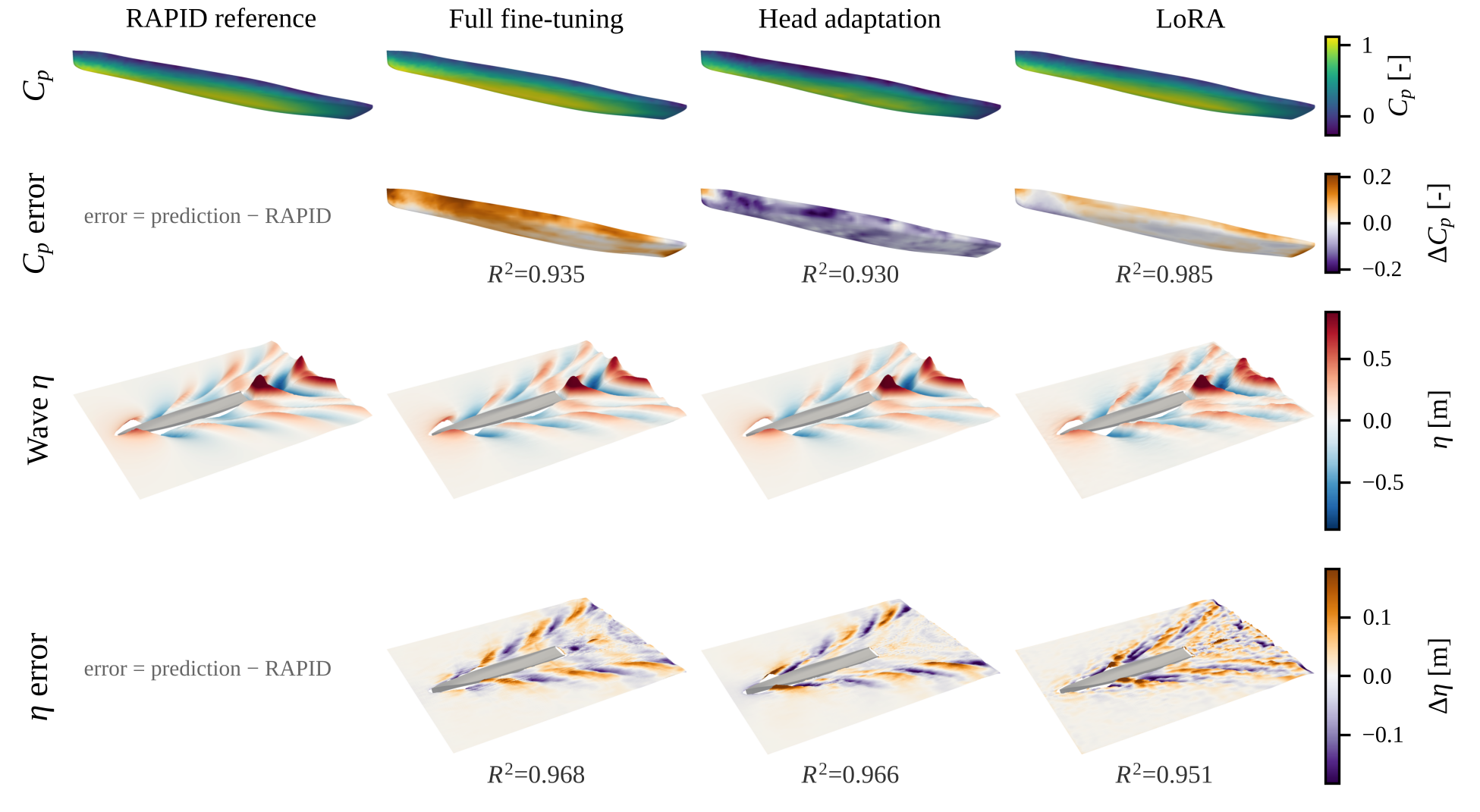}
    \caption{Dredger $\rightarrow$ yacht. Straight-bow yacht test case with $L = 100$\,m at $\Fn = 0.28$. The last column is LoRA.}
  \end{subfigure}
  \caption{Predicted fields for models adapted with 25\% of the target training hulls. Rows show the hull $\Cp$, its error, the wave elevation $\eta$ and its error, with the case $R^2$ below each error plot. Errors are prediction minus RAPID. The wave elevation is exaggerated ten times, and the half-domain solution is mirrored.}
  \label{fig:fields}
\end{figure}

Figure~\ref{fig:fields} shows one held-out case per direction, for models adapted with 25\% of the target hulls. All models use seed 3. The case shown is the one whose pressure and wave $R^2$, averaged over the three strategies, lie closest to the median of the test set.

For the dredger, all strategies capture the overall pressure distribution. FT underpredicts $\Cp$ over the hull bottom, and LoRA-all at rank 128 gives the closest pressure field, with a case $\Cp$ $R^2$ of 0.998. HA gives the best wave field, with a case $R^2$ of 0.937 against 0.892 for FT and 0.877 for LoRA-all. For the yacht, LoRA gives the closest pressure field, with a case $\Cp$ $R^2$ of 0.985 against 0.935 for FT and 0.930 for HA. FT and HA show offsets of opposite sign over large parts of the hull. All strategies reproduce the yacht wave system well, with case $R^2$ values of 0.95 to 0.97. The remaining errors lie in the diverging wave crests behind the hull. Both cases agree with the averages in Section~\ref{sec:target}.

% =====================================================================
\section{Discussion}\label{sec:discussion}

\subsection{Interpretation}\label{sec:interpretation}

\paragraph{Output-dependent adaptation}
The pressure head and the wave decoder compute different things. The pressure head maps shared point features to one value per point. A small update of these features and of a light head fits a new family, which suits LoRA. The wave decoder builds a whole field from one global vector. It holds most of the parameters of the model, and its output pattern changes between the families. Dredger waves are shorter than yacht waves relative to the hull length (Figure~\ref{fig:data}b), so the decoder must form different spatial patterns.

HA retrains the full decoder and gives the best waves. LoRA adapts only the two ends of the decoder and gives the lowest dredger wave accuracy. LoRA-all adapts every decoder stage and closes 48 to 78\% of the gap. This placement step adds 0.31 million parameters and brings a large gain. A fourfold rank adds thirteen times as many parameters and brings a small gain. Parameter count alone therefore explains little of the gain. For dredger waves, adapter coverage of the decoder matters more than adapter capacity. A test at matched parameter count would separate placement from capacity fully. A similar sensitivity of LoRA to the architecture has been reported for neural operators \cite{zhang2025fadapter}.

HA keeps the encoder frozen and still gives the best waves. The encoder features learned on one family therefore carry over to the waves of the other family. In car aerodynamics, a frozen geometry encoder failed on new vehicle families \cite{keum2026adapting}. One possible reason is the parameter split. In our model the heads hold 95.5\% of the parameters, so retraining them leaves a large adaptable capacity.

The strength of LoRA on pressure with little data has two candidate causes. Its few trainable parameters limit overfitting, and its frozen BatchNorm statistics keep the source features stable. Preliminary runs in which LoRA updated these statistics failed at 5\% data. The present design leaves the two effects confounded. Normalisation statistics also proved critical in the car study \cite{keum2026adapting}.

\paragraph{Direction of transfer}
Wave transfer works better from dredgers to yachts than the other way round. Each family is compared with its own full-data scratch reference. With 5\% of the target hulls, HA comes within 0.05 of that reference on yachts and stays 0.13 below it on dredgers. LoRA reaches the yacht reference at 75\% and stays 0.21 below the dredger reference at full data.

Figure~\ref{fig:data}b shows two differences between the families that may explain this. The dredgers cover three Froude numbers in a narrow band, while the yachts cover six over a wider band. The shortest dredger waves are also 1.7 times shorter than the shortest yacht waves. A decoder trained on yachts must therefore produce finer wave patterns than it has seen. A decoder trained on dredgers moves to coarser patterns over a broader range. Producing finer patterns may require more new decoder capacity. The hull shapes also differ between the families, so in this study the effect of the operating range is entangled with the effect of the geometry. A test with matched Froude numbers would separate the two.

\paragraph{One model for several vessel families}
Every adapted model loses accuracy on its source family. The $\Cp$ error on the source family grows 5 to 37 times, and the source wave $R^2$ drops below zero for almost all runs (Appendix~\ref{app:forgetting}). FT overwrites the source model and loses the most. For LoRA and HA the source model stays intact. Switching off the adapters, or restoring the source heads with their BatchNorm statistics, recovers it exactly. The joint model is an alternative, but it loses yacht pressure accuracy (Section~\ref{sec:reference}).

A practical setup is therefore a shared source model with one set of adapters or heads per family. For a new family, the results point to LoRA for the pressure path and a retrained or fully adapted wave decoder. LoRA also adapts the shared encoder, while HA reached its wave accuracy on the frozen encoder. Whether both gains hold in one model therefore remains to be tested.

\subsection{Limitations}\label{sec:limitations}

\textit{Physical fidelity.} The reference data come from a potential-flow solver without viscous effects. The results therefore measure transfer against RAPID. Transfer to viscous or experimental data remains open. The evaluation covers field accuracy, and integrated loads such as the pressure drag remain to be evaluated.

\textit{Design and operating space.} The data cover two vessel families from three parent hulls, each at three speeds. The adapter study covers \YD\ only. Wider sets of vessel families and operating ranges remain to be tested.

\textit{Architecture.} In ShipNet the wave decoder holds most of the parameters. The ranking of the strategies may change for a model with another parameter split or another field representation.

\textit{Data and variability.} Each data fraction uses one subset of target hulls and one source model. The reported spread therefore covers the three training seeds only, and the joint model has one seed. Early stopping uses the full target validation split at every fraction, so at 5\% five training hulls are paired with 20 or 21 validation hulls. The data fractions therefore describe the training data. The full number of new target simulations also includes the validation hulls.

\textit{Training and model selection.} All strategies share one training schedule. They differ in the number of trainable parameters and in the BatchNorm treatment, and the separate effects of the two remain untested. Many LoRA runs reached the 150-epoch limit, so longer training or tuning per strategy may change the ranking. The checkpoint is selected on the total validation loss, which trades the two outputs against each other (Section~\ref{sec:decoder}).

% =====================================================================
\section{Conclusions}\label{sec:conclusions}

This study transferred a neural ship hydrodynamics surrogate between yachts and dredgers in both directions. Four adaptation strategies were compared at five amounts of target training data. The best strategy depends on the predicted quantity.

For hull pressure, LoRA gives the lowest mean error in 8 of the 10 settings. It matches a scratch model trained on all target hulls with 5\% of the dredger training hulls and 50\% of the yacht training hulls, using adapters of 4.6\% of the base model size. For the wave field, head adaptation gives the highest mean $R^2$ in 8 of the 10 settings. With 5\% of the yacht training hulls it reaches a wave $R^2$ of 0.93, against 0.44 from scratch. Full fine-tuning is best in 2 of the 20 settings across both outputs.

For LoRA on dredger waves, adapter placement matters more than rank. Adapters on every decoder stage close 48 to 78\% of the gap to head adaptation with few extra parameters. A fourfold rank gives a smaller gain. In a multi-output surrogate, each output can therefore need its own adaptation and its own share of trainable capacity.

Future work will test LoRA for the pressure path together with a fully adapted wave decoder in one model. It will also evaluate integrated loads such as the pressure drag. The wave head currently sees one global vector and two scalars. Giving it the hull footprint and a wavelength prior based on the Froude number targets the dredger wave gap found here. Newer field architectures distribute their parameters differently, so the ranking of the strategies needs testing on them. Pretraining on a broad multi-family dataset with viscous flow, such as that of APPv2 \cite{han2026appv2}, followed by adaptation to a new family, would extend this work to viscous data.

% \section*{Data availability}
% %% NOTE HERE: add the data and code statement once the CRS position is known.
% [To be confirmed.]

\bibliographystyle{unsrtnat}
\bibliography{references}

% =====================================================================
\clearpage
\appendix
\raggedbottom
\floatplacement{table}{H}
\section{Adapter locations}\label{app:adapters}
This appendix lists the layers that carry LoRA adapters. Figure~\ref{fig:method}b and Table~\ref{tab:strategies} show the adapted parts at block level. Each adapter adds the low-rank update of Equation~\eqref{eq:lora} to one linear or convolution layer. All original parameters and all BatchNorm statistics stay frozen.
\begin{itemize}[topsep=0pt, itemsep=2.0pt, leftmargin=*]
  \item \textbf{Input transform network.} The three convolution layers and the three linear layers, including the final $3\times3$ transform.
  \item \textbf{Encoder.} The five EdgeConv convolution layers and the final convolution to the 1024-dimensional latent vector.
  \item \textbf{Wet/dry head.} Two convolution layers and the output layer.
  \item \textbf{Pressure head.} Three convolution layers and the output layer.
  \item \textbf{Wave decoder, bottleneck variant.} The initial projection, the first up-sampling stage with its two convolutions ($8 \times 8$ map) and the final convolution.
  \item \textbf{Wave decoder, LoRA-all.} In addition, the up-sampling stages two to six with their two convolutions each, from $16 \times 16$ to $256 \times 256$.
\end{itemize}
At rank 32 the bottleneck variant adds 1.05 million trainable parameters. LoRA-all adds 1.36, 2.71 and 5.42 million at ranks 32, 64 and 128.

\section{Full results}\label{app:full}
This appendix gives the complete target-family results of the main campaign. The main text compares the strategies by the pressure MAE and the wave $R^2$ (Tables~\ref{tab:pressure} and~\ref{tab:wave}). Tables~\ref{tab:full_A1} and~\ref{tab:full_A2} add the pressure $R^2$, the wave MAE in metres, the wet/dry accuracy and the training time. Each table covers one transfer direction and groups the four strategies by data fraction. Values are means over three seeds with the population standard deviation.

\begin{table}[ht]
\centering
\footnotesize
\setlength{\tabcolsep}{5pt}
\caption{Full target-family results. Yacht $\rightarrow$ dredger, scored on the dredger test set (63 cases). Mean $\pm$ standard deviation over three seeds. Wet is the wet/dry accuracy on the hull points. Time is the mean training time per run on an RTX~4000 Ada laptop GPU.}
\label{tab:full_A1}
\begin{tabular}{llcccccr}
\toprule
Data & Strategy & $C_p$ MAE & $C_p$ $R^2$ & Wave $R^2$ & Wave MAE [m] & Wet & Time [min] \\
\midrule
5\% & Scratch & 0.255 $\pm$ 0.023 & 0.961 $\pm$ 0.007 & 0.610 $\pm$ 0.096 & 0.040 $\pm$ 0.005 & 0.970 $\pm$ 0.003 & 2 \\
 & FT & 0.763 $\pm$ 0.159 & 0.734 $\pm$ 0.088 & 0.773 $\pm$ 0.020 & 0.031 $\pm$ 0.001 & 0.978 $\pm$ 0.002 & 3 \\
 & HA & 0.781 $\pm$ 0.155 & 0.696 $\pm$ 0.105 & 0.802 $\pm$ 0.016 & 0.028 $\pm$ 0.001 & 0.979 $\pm$ 0.003 & 3 \\
 & LoRA & 0.154 $\pm$ 0.004 & 0.985 $\pm$ 0.000 & 0.528 $\pm$ 0.012 & 0.041 $\pm$ 0.000 & 0.984 $\pm$ 0.000 & 4 \\
\addlinespace[2pt]
25\% & Scratch & 0.195 $\pm$ 0.010 & 0.979 $\pm$ 0.004 & 0.773 $\pm$ 0.009 & 0.031 $\pm$ 0.000 & 0.980 $\pm$ 0.001 & 4 \\
 & FT & 0.163 $\pm$ 0.015 & 0.985 $\pm$ 0.002 & 0.841 $\pm$ 0.017 & 0.024 $\pm$ 0.002 & 0.986 $\pm$ 0.001 & 6 \\
 & HA & 0.179 $\pm$ 0.004 & 0.979 $\pm$ 0.001 & 0.830 $\pm$ 0.008 & 0.024 $\pm$ 0.001 & 0.977 $\pm$ 0.007 & 4 \\
 & LoRA & 0.106 $\pm$ 0.012 & 0.992 $\pm$ 0.002 & 0.668 $\pm$ 0.051 & 0.034 $\pm$ 0.003 & 0.985 $\pm$ 0.000 & 5 \\
\addlinespace[2pt]
50\% & Scratch & 0.177 $\pm$ 0.006 & 0.983 $\pm$ 0.002 & 0.825 $\pm$ 0.045 & 0.027 $\pm$ 0.004 & 0.986 $\pm$ 0.001 & 7 \\
 & FT & 0.122 $\pm$ 0.011 & 0.991 $\pm$ 0.002 & 0.912 $\pm$ 0.022 & 0.017 $\pm$ 0.002 & 0.985 $\pm$ 0.002 & 10 \\
 & HA & 0.132 $\pm$ 0.020 & 0.989 $\pm$ 0.004 & 0.900 $\pm$ 0.034 & 0.018 $\pm$ 0.004 & 0.989 $\pm$ 0.001 & 7 \\
 & LoRA & 0.102 $\pm$ 0.007 & 0.993 $\pm$ 0.001 & 0.699 $\pm$ 0.020 & 0.032 $\pm$ 0.001 & 0.985 $\pm$ 0.000 & 6 \\
\addlinespace[2pt]
75\% & Scratch & 0.161 $\pm$ 0.024 & 0.987 $\pm$ 0.003 & 0.921 $\pm$ 0.012 & 0.017 $\pm$ 0.001 & 0.990 $\pm$ 0.000 & 14 \\
 & FT & 0.147 $\pm$ 0.021 & 0.987 $\pm$ 0.002 & 0.904 $\pm$ 0.039 & 0.018 $\pm$ 0.004 & 0.982 $\pm$ 0.004 & 10 \\
 & HA & 0.115 $\pm$ 0.011 & 0.992 $\pm$ 0.001 & 0.934 $\pm$ 0.008 & 0.014 $\pm$ 0.001 & 0.988 $\pm$ 0.002 & 9 \\
 & LoRA & 0.115 $\pm$ 0.015 & 0.993 $\pm$ 0.002 & 0.720 $\pm$ 0.031 & 0.030 $\pm$ 0.002 & 0.986 $\pm$ 0.001 & 8 \\
\addlinespace[2pt]
100\% & Scratch & 0.166 $\pm$ 0.026 & 0.985 $\pm$ 0.004 & 0.933 $\pm$ 0.004 & 0.016 $\pm$ 0.000 & 0.987 $\pm$ 0.003 & 16 \\
 & FT & 0.138 $\pm$ 0.014 & 0.988 $\pm$ 0.003 & 0.898 $\pm$ 0.030 & 0.019 $\pm$ 0.003 & 0.985 $\pm$ 0.002 & 10 \\
 & HA & 0.099 $\pm$ 0.008 & 0.994 $\pm$ 0.001 & 0.961 $\pm$ 0.001 & 0.011 $\pm$ 0.000 & 0.987 $\pm$ 0.001 & 10 \\
 & LoRA & 0.115 $\pm$ 0.017 & 0.992 $\pm$ 0.001 & 0.724 $\pm$ 0.016 & 0.030 $\pm$ 0.001 & 0.985 $\pm$ 0.000 & 9 \\
\bottomrule
\end{tabular}
\end{table}
\begin{table}[ht]
\centering
\footnotesize
\setlength{\tabcolsep}{5pt}
\caption{Full target-family results. Dredger $\rightarrow$ yacht, scored on the yacht test set (66 cases). Mean $\pm$ standard deviation over three seeds. Wet is the wet/dry accuracy on the hull points. Time is the mean training time per run on an RTX~4000 Ada laptop GPU.}
\label{tab:full_A2}
\begin{tabular}{llcccccr}
\toprule
Data & Strategy & $C_p$ MAE & $C_p$ $R^2$ & Wave $R^2$ & Wave MAE [m] & Wet & Time [min] \\
\midrule
5\% & Scratch & 0.065 $\pm$ 0.006 & 0.964 $\pm$ 0.004 & 0.441 $\pm$ 0.120 & 0.077 $\pm$ 0.011 & 0.974 $\pm$ 0.005 & 2 \\
 & FT & 0.108 $\pm$ 0.009 & 0.917 $\pm$ 0.013 & 0.898 $\pm$ 0.006 & 0.033 $\pm$ 0.001 & 0.970 $\pm$ 0.004 & 2 \\
 & HA & 0.134 $\pm$ 0.006 & 0.840 $\pm$ 0.020 & 0.928 $\pm$ 0.001 & 0.026 $\pm$ 0.000 & 0.977 $\pm$ 0.002 & 2 \\
 & LoRA & 0.067 $\pm$ 0.001 & 0.959 $\pm$ 0.004 & 0.548 $\pm$ 0.012 & 0.075 $\pm$ 0.001 & 0.977 $\pm$ 0.001 & 3 \\
\addlinespace[2pt]
25\% & Scratch & 0.051 $\pm$ 0.011 & 0.977 $\pm$ 0.008 & 0.850 $\pm$ 0.109 & 0.035 $\pm$ 0.010 & 0.978 $\pm$ 0.005 & 5 \\
 & FT & 0.082 $\pm$ 0.019 & 0.939 $\pm$ 0.025 & 0.943 $\pm$ 0.011 & 0.025 $\pm$ 0.002 & 0.976 $\pm$ 0.002 & 4 \\
 & HA & 0.091 $\pm$ 0.006 & 0.917 $\pm$ 0.017 & 0.955 $\pm$ 0.004 & 0.021 $\pm$ 0.001 & 0.977 $\pm$ 0.002 & 3 \\
 & LoRA & 0.044 $\pm$ 0.001 & 0.980 $\pm$ 0.001 & 0.941 $\pm$ 0.002 & 0.026 $\pm$ 0.000 & 0.979 $\pm$ 0.000 & 7 \\
\addlinespace[2pt]
50\% & Scratch & 0.051 $\pm$ 0.010 & 0.980 $\pm$ 0.007 & 0.959 $\pm$ 0.005 & 0.022 $\pm$ 0.001 & 0.976 $\pm$ 0.003 & 9 \\
 & FT & 0.066 $\pm$ 0.014 & 0.962 $\pm$ 0.015 & 0.952 $\pm$ 0.015 & 0.021 $\pm$ 0.001 & 0.977 $\pm$ 0.002 & 8 \\
 & HA & 0.086 $\pm$ 0.024 & 0.926 $\pm$ 0.036 & 0.972 $\pm$ 0.001 & 0.017 $\pm$ 0.000 & 0.975 $\pm$ 0.003 & 7 \\
 & LoRA & 0.036 $\pm$ 0.001 & 0.986 $\pm$ 0.001 & 0.954 $\pm$ 0.003 & 0.023 $\pm$ 0.001 & 0.979 $\pm$ 0.001 & 11 \\
\addlinespace[2pt]
75\% & Scratch & 0.042 $\pm$ 0.003 & 0.984 $\pm$ 0.003 & 0.957 $\pm$ 0.006 & 0.022 $\pm$ 0.002 & 0.976 $\pm$ 0.002 & 12 \\
 & FT & 0.082 $\pm$ 0.010 & 0.954 $\pm$ 0.010 & 0.960 $\pm$ 0.006 & 0.021 $\pm$ 0.002 & 0.974 $\pm$ 0.003 & 9 \\
 & HA & 0.055 $\pm$ 0.004 & 0.975 $\pm$ 0.003 & 0.973 $\pm$ 0.001 & 0.016 $\pm$ 0.000 & 0.975 $\pm$ 0.003 & 8 \\
 & LoRA & 0.032 $\pm$ 0.002 & 0.989 $\pm$ 0.001 & 0.966 $\pm$ 0.001 & 0.019 $\pm$ 0.001 & 0.978 $\pm$ 0.001 & 16 \\
\addlinespace[2pt]
100\% & Scratch & 0.042 $\pm$ 0.005 & 0.984 $\pm$ 0.003 & 0.973 $\pm$ 0.004 & 0.017 $\pm$ 0.001 & 0.973 $\pm$ 0.005 & 18 \\
 & FT & 0.079 $\pm$ 0.005 & 0.955 $\pm$ 0.003 & 0.971 $\pm$ 0.002 & 0.017 $\pm$ 0.001 & 0.975 $\pm$ 0.004 & 13 \\
 & HA & 0.061 $\pm$ 0.006 & 0.967 $\pm$ 0.009 & 0.975 $\pm$ 0.001 & 0.015 $\pm$ 0.000 & 0.975 $\pm$ 0.002 & 9 \\
 & LoRA & 0.031 $\pm$ 0.002 & 0.991 $\pm$ 0.001 & 0.974 $\pm$ 0.002 & 0.016 $\pm$ 0.001 & 0.978 $\pm$ 0.001 & 21 \\
\bottomrule
\end{tabular}
\end{table}

The yacht test set mixes the two bow forms. Table~\ref{tab:bow} splits the \DY\ results into the 33 straight-bow and the 33 bulbous-bow test cases, for three of the five data fractions. It shows whether the averages in the main text hold for both bow forms.

\begin{table}[ht]
\centering
\footnotesize
\setlength{\tabcolsep}{5pt}
\caption{Dredger $\rightarrow$ yacht results per bow form (33 test cases each). Mean over three seeds.}
\label{tab:bow}
\begin{tabular}{llcccc}
\toprule
 & & \multicolumn{2}{c}{$C_p$ MAE} & \multicolumn{2}{c}{Wave $R^2$} \\
\cmidrule(lr){3-4}\cmidrule(lr){5-6}
Data & Strategy & Straight bow & Bulbous bow & Straight bow & Bulbous bow \\
\midrule
5\% & Scratch & 0.060 & 0.071 & 0.509 & 0.373 \\
 & FT & 0.070 & 0.145 & 0.888 & 0.907 \\
 & HA & 0.118 & 0.151 & 0.919 & 0.938 \\
 & LoRA & 0.061 & 0.073 & 0.597 & 0.498 \\
\addlinespace[2pt]
25\% & Scratch & 0.046 & 0.056 & 0.857 & 0.843 \\
 & FT & 0.068 & 0.096 & 0.949 & 0.937 \\
 & HA & 0.089 & 0.094 & 0.951 & 0.960 \\
 & LoRA & 0.042 & 0.045 & 0.947 & 0.936 \\
\addlinespace[2pt]
100\% & Scratch & 0.037 & 0.047 & 0.979 & 0.966 \\
 & FT & 0.057 & 0.100 & 0.979 & 0.963 \\
 & HA & 0.047 & 0.074 & 0.982 & 0.969 \\
 & LoRA & 0.027 & 0.034 & 0.980 & 0.968 \\
\bottomrule
\end{tabular}
\end{table}

\section{Adapter placement and rank}\label{app:ablation}
This appendix gives the numbers behind Figure~\ref{fig:decoder} and Section~\ref{sec:decoder}. LoRA-all was trained for \YD\ only, at three ranks and five data fractions with three seeds each. Table~\ref{tab:ablation} reports the dredger test set at two checkpoints. The loss-selected checkpoint is the one used for every result in the main text. The final epoch is the last training epoch of each run. It shows how the balance between pressure and waves shifts when training continues.

\begin{table}[H]
\centering
\footnotesize
\setlength{\tabcolsep}{5pt}
\caption{LoRA-all on the dredger test set, mean $\pm$ standard deviation over three seeds. The bottleneck LoRA reaches a wave $R^2$ of 0.528, 0.668, 0.699, 0.720 and 0.724 at the five fractions.}
\label{tab:ablation}
\begin{tabular}{llcccc}
\toprule
& & \multicolumn{2}{c}{Loss-selected checkpoint} & \multicolumn{2}{c}{Final epoch} \\
\cmidrule(lr){3-4}\cmidrule(lr){5-6}
Data & Rank & $\Cp$ MAE & Wave $R^2$ & $\Cp$ MAE & Wave $R^2$ \\
\midrule
5\% & 32 & 0.150 $\pm$ 0.001 & 0.688 $\pm$ 0.008 & 0.172 $\pm$ 0.009 & 0.705 $\pm$ 0.000 \\
 & 64 & 0.141 $\pm$ 0.006 & 0.724 $\pm$ 0.015 & 0.180 $\pm$ 0.009 & 0.731 $\pm$ 0.011 \\
 & 128 & 0.129 $\pm$ 0.002 & 0.733 $\pm$ 0.021 & 0.222 $\pm$ 0.038 & 0.749 $\pm$ 0.012 \\
\addlinespace[2pt]
25\% & 32 & 0.110 $\pm$ 0.003 & 0.794 $\pm$ 0.013 & 0.182 $\pm$ 0.009 & 0.809 $\pm$ 0.019 \\
 & 64 & 0.103 $\pm$ 0.006 & 0.791 $\pm$ 0.017 & 0.184 $\pm$ 0.031 & 0.812 $\pm$ 0.005 \\
 & 128 & 0.102 $\pm$ 0.016 & 0.794 $\pm$ 0.019 & 0.223 $\pm$ 0.015 & 0.786 $\pm$ 0.039 \\
\addlinespace[2pt]
50\% & 32 & 0.110 $\pm$ 0.020 & 0.814 $\pm$ 0.031 & 0.236 $\pm$ 0.043 & 0.867 $\pm$ 0.030 \\
 & 64 & 0.104 $\pm$ 0.004 & 0.821 $\pm$ 0.038 & 0.244 $\pm$ 0.037 & 0.866 $\pm$ 0.037 \\
 & 128 & 0.121 $\pm$ 0.021 & 0.808 $\pm$ 0.033 & 0.263 $\pm$ 0.044 & 0.817 $\pm$ 0.043 \\
\addlinespace[2pt]
75\% & 32 & 0.136 $\pm$ 0.023 & 0.869 $\pm$ 0.042 & 0.285 $\pm$ 0.052 & 0.897 $\pm$ 0.041 \\
 & 64 & 0.127 $\pm$ 0.013 & 0.830 $\pm$ 0.024 & 0.235 $\pm$ 0.021 & 0.889 $\pm$ 0.046 \\
 & 128 & 0.124 $\pm$ 0.035 & 0.849 $\pm$ 0.052 & 0.315 $\pm$ 0.030 & 0.910 $\pm$ 0.037 \\
\addlinespace[2pt]
100\% & 32 & 0.116 $\pm$ 0.023 & 0.838 $\pm$ 0.043 & 0.246 $\pm$ 0.050 & 0.870 $\pm$ 0.037 \\
 & 64 & 0.133 $\pm$ 0.043 & 0.848 $\pm$ 0.065 & 0.269 $\pm$ 0.072 & 0.895 $\pm$ 0.044 \\
 & 128 & 0.116 $\pm$ 0.009 & 0.814 $\pm$ 0.022 & 0.353 $\pm$ 0.029 & 0.890 $\pm$ 0.020 \\
\bottomrule
\end{tabular}
\end{table}

\section{Accuracy on the source family}\label{app:forgetting}
This appendix supports the discussion of source-family accuracy in Section~\ref{sec:interpretation}. Every adapted model was also scored on the test cases of its source family. Table~\ref{tab:forgetting} gives the pressure error on that family after adaptation, for three of the five data fractions. The factor in brackets compares it with the source model before transfer, which has a $\Cp$ MAE of 0.046 for the yacht model and 0.162 for the dredger model. The table lists pressure only, because the source wave $R^2$ drops below zero for almost all runs. For LoRA-all the yacht $\Cp$ MAE after adaptation lies between 0.36 and 0.60, and the yacht wave $R^2$ stays below zero for every rank and fraction.

\begin{table}[H]
\centering
\footnotesize
\caption{Source-family $\Cp$ MAE after adaptation, mean over three seeds, with the factor relative to the source model before transfer.}
\label{tab:forgetting}
\begin{tabular}{llcc}
\toprule
Data & Strategy & Yacht $\rightarrow$ dredger, yacht test & Dredger $\rightarrow$ yacht, dredger test \\
\midrule
5\% & FT & 1.70 (37$\times$) & 2.63 (16$\times$) \\
 & HA & 0.66 (14$\times$) & 1.02 (6$\times$) \\
 & LoRA & 0.62 (14$\times$) & 1.34 (8$\times$) \\
\addlinespace[2pt]
25\% & FT & 1.37 (30$\times$) & 2.46 (15$\times$) \\
 & HA & 1.07 (23$\times$) & 0.86 (5$\times$) \\
 & LoRA & 0.53 (12$\times$) & 2.18 (13$\times$) \\
\addlinespace[2pt]
100\% & FT & 1.08 (23$\times$) & 2.85 (18$\times$) \\
 & HA & 0.71 (16$\times$) & 0.92 (6$\times$) \\
 & LoRA & 0.41 (9$\times$) & 2.03 (13$\times$) \\
\bottomrule
\end{tabular}
\end{table}

\end{document}